\documentclass[conference]{IEEEtran}
\IEEEoverridecommandlockouts
\usepackage[T1]{fontenc}
\usepackage{cite}
\usepackage{amsmath,amssymb,amsfonts}
\usepackage{graphicx}
\usepackage{booktabs}
\usepackage{multirow}
\usepackage{xcolor}
\usepackage{url}
\usepackage{tikz}
\usetikzlibrary{arrows.meta}
\graphicspath{{figures/}{../paper_assets/figures_print/}}

\newcommand{\px}{\,px}
\newcommand{\extN}{1233}
\newcommand{\extApexN}{2119}
\newcommand{\extTipN}{2067}
\newcommand{\extP}{79.8}
\newcommand{\extR}{68.8}
\newcommand{\extF}{73.7}
\newcommand{\extFci}{72.6--74.9}
\newcommand{\extFrange}{71.1--75.4}
\newcommand{\extFeight}{55.0}

\newcommand{\extApexF}{69.7}

\newcommand{\extTipF}{77.7}

\newcommand{\extApexMRE}{7.47}
\newcommand{\extTipMRE}{5.16}

\newcommand{\extAUCpred}{0.93}
\newcommand{\extAUCref}{0.98}

\newcommand{\extRecUnder}{36}
\newcommand{\extRecCorrect}{70}
\newcommand{\extRecOver}{36}
\newcommand{\extNunder}{729}
\newcommand{\extNcorrect}{1142}
\newcommand{\extNover}{168}
\newcommand{\extYF}{70.6}

\begin{document}
\title{Locating the Root Apex and Root-Filling End on Periapical Radiographs: A Methods Comparison of Heatmap Regression and YOLO Baselines without Clinical Validation}

\author{
\IEEEauthorblockN{1\textsuperscript{st} Muhammad Mustafa Shah}
\IEEEauthorblockA{\textit{Ghulam Ishaq Khan Institute of} \\
\textit{Engineering Sciences and Technology} \\
KPK, Pakistan \\
muhammadmustafashah01@gmail.com}
\and
\IEEEauthorblockN{2\textsuperscript{nd} Safia Baloch}
\IEEEauthorblockA{\textit{Ghulam Ishaq Khan Institute of} \\
\textit{Engineering Sciences and Technology} \\
KPK, Pakistan \\
safia.baloch@giki.edu.pk}
\and
\IEEEauthorblockN{3\textsuperscript{rd} Hussain Ahmed}
\IEEEauthorblockA{\textit{Ghulam Ishaq Khan Institute of} \\
\textit{Engineering Sciences and Technology} \\
KPK, Pakistan \\
hussainahd.199@gmail.com}
}

\maketitle

\begin{abstract}
The distance from the end of a root canal filling to the radiographic root apex is the main radiographic criterion of technical quality in endodontics, yet published deep-learning tools mostly output a quality class rather than the two endpoints. We treat the task as multi-instance landmark localisation, predicting the root apex and the filling end for every root in a whole periapical radiograph, and ask whether heatmap regression or a YOLO detector is the better representation. This is a methods comparison without clinical validation. On 261 public radiographs of undocumented origin we compare a bottom-up heatmap network with nine trained pseudo-box detector configurations and a keypoint-pose model under one protocol: five repeats of five-fold cross-validation for the core comparison, with repeated exposures of the same tooth kept in one fold, operating points chosen on validation data, and a bootstrap over images and training repeats. The median annotated apex-to-filling distance is 21.6\px, so only strict matching radii bear on measurement. At those radii an advantage of the heatmap network over the best detector, YOLOv8n, is not established: F1 is 66.9\% and 64.5\% at 8\px{} (difference 2.4, 95\% CI 0.5 to 4.3; $p=0.19$ after adjustment across the 18 tests of this comparison) and 49.1\% and 48.7\% at 4\px{} (0.4, CI $-1.5$ to $2.4$), and matched points are equally precise. At 10\px{} and at the loose, pre-specified radius of 20\px{} the heatmap network is ahead (20\px: 81.4\% vs.\ 76.9\%; difference 4.5, CI 2.8--6.3), in all five repeats; the lead at 20\px{} also holds when each of the five source sets is held out in turn. In an earlier set of five repeats, with ungrouped folds and two versions of the detector library, the difference was 3.3 at 20\px{} and 0.3 at 8\px, so the comparison at strict radii depends on the training runs. Pose regression is clearly worse at strict radii, and neither a learned pairing head nor a larger encoder helps. The filling end is located far more reliably than the apex (mean error 2.7 vs.\ 7.0\px). The apex is not simply inferred from the filling end (F1 of that shortcut 42--46\%), but recovery of a root falls with the distance to be measured, from 75\% of pairs below 10\px{} to 38\% at 40\px{} or more. On \extN{} external radiographs (RCT-PEARL), without adaptation, F1 at 20\px{} fell to \extF\% for the heatmap network and \extYF\% for YOLOv8n, and screening for under-filling, with the threshold set on a calibration half and unrecovered roots counted as missed, reached a sensitivity of only 20--30\%. No clinical utility is established: the data lack documented provenance, pixel spacing, a second annotator and patient identifiers.
\end{abstract}


\section{Introduction}

How far a root canal filling stops from the root apex is one of the few technical factors with a demonstrated relation to treatment outcome: in a meta-analysis of 63 studies, a filling extending to within 2\,mm of the radiographic apex was one of four factors that significantly improved success~\cite{ng2008outcome2}. The distance is read by eye from a periapical radiograph, and readers disagree; six observers reached complete agreement on which fillings were adequate for only 25\% of 119 roots~\cite{reit1983observer}.

Deep-learning tools for this assessment mostly classify. A detector labels a tooth or its apical region as acceptable or not~\cite{jin2025rcfquality}, and a 2026 systematic review of 13 studies lists no approach built on landmark measurement~\cite{guimaraes2026sr}. Two studies measure a distance: one segments the filling but has the clinician mark the apex~\cite{celik2025rcflength}; the other takes the lowest pixel of a tooth mask and of a filling mask as the two endpoints, which gives one apex per tooth and no estimate of endpoint accuracy~\cite{hsu2026multitask}. Predicting the two endpoints as landmarks, for every root, would make the measurement inspectable, but we found no study that trains and evaluates such a model.

Doing so raises a question on which the dental-imaging literature is divided. Heatmap regression is the standard for cephalometric landmarks~\cite{wang2016benchmark}. YOLO detectors~\cite{jocher2024yolo11} are increasingly used instead, with a small box drawn around each landmark~\cite{kotula2026yoloceph} or with keypoint-pose heads~\cite{maji2022yolopose}. Direct comparisons disagree and depend on the error threshold~\cite{banks2026periodontal,tian2026abl}; they concern fixed landmark sets and top-down pipelines. Here the number of landmarks varies between images, same-type landmarks lie close together in multi-rooted teeth, and the clinical quantity derives from a pair.

Our contributions are these.
\begin{enumerate}
\item We formulate assessment of root-filling length as per-root localisation of two landmark types on whole periapical radiographs and evaluate it at landmark and at pair level. To our knowledge, learned landmark models for both endpoints have not been evaluated before; the supporting literature search was not systematic.
\item We compare a bottom-up heatmap network with pseudo-box detection (nine trained configurations: three box sizes, five detector variants, two further training settings; and test-time augmentation) and with pose regression on identical splits, and report the comparison at matching radii from 4 to 20\px{} instead of at one.
\item We test the trained heatmap and YOLO models, unchanged, on an independent public dataset, and repeat the internal comparison with each source set held out.
\item We examine what limits the measurement: a trivial apex baseline, recovery and error as a function of the annotated distance, and agreement of the derived distance.
\item We report the negative results: an advantage of heatmap regression over a small box detector that shrinks with the matching radius and is not established at 8\px{} or below, no benefit from a learned pairing head or a larger encoder, and worse results from a larger detector.
\end{enumerate}

\section{Related Work}

\subsection{Root-filling length from radiographs}
Table~\ref{tab:related} lists the closest work. Jin \emph{et al.}~\cite{jin2025rcfquality} detect the apical region of the filling with YOLOv5 and classify it as correct or incorrect, with an external test set from a second centre; the review of Guimar\~aes and Matos~\cite{guimaraes2026sr} covers further classifiers on periapical, panoramic and CBCT images. \c{C}elik \emph{et al.}~\cite{celik2025rcflength} segment fillings and measure to a manually marked apex. The AGMB-Transformer~\cite{li2022agmb} detects twenty landmarks on single-tooth crops as input to a classifier of under-, correct and over-filling, without reporting their error. Hsu \emph{et al.}~\cite{hsu2026multitask} derive both endpoints by rule from YOLO11 segmentation masks. None reports landmark-level accuracy for the two endpoints.

\begin{table}[t]
\caption{Closest prior work. ``Learned'': direct output of a trained landmark model.}
\label{tab:related}
\centering
\footnotesize
\setlength{\tabcolsep}{2.6pt}
\begin{tabular}{@{}lrlll@{}}
\toprule
Study & $N$ & Apex & Filling end & Point error \\
\midrule
Jin~\cite{jin2025rcfquality} & 1508 & -- & class of a box & no \\
\c{C}elik~\cite{celik2025rcflength} & 597 & manual & segmentation & no \\
Li~\cite{li2022agmb} & 245 & learned, crops & learned, crops & no \\
Hsu~\cite{hsu2026multitask} & n/s & mask rule & mask rule & no \\
This work & 261 & learned & learned & yes \\
\bottomrule
\end{tabular}
\end{table}

\subsection{Landmarks on periapical radiographs}
Learned landmarks on periapical images exist for periodontal bone loss: a stacked hourglass network on 340 radiographs~\cite{danks2021periodontal} and a comparison of pose models on 192~\cite{banks2026periodontal}. DenPAR~\cite{rasnayaka2025denpar} provides 1000 radiographs with one apex keypoint per root; its YOLOv8-pose baseline reached an average precision of only 0.31 for apices. RCT-PEARL~\cite{rasnayake2026rctpearl} annotates filling instances, root apices and filling-length labels on treated teeth; we use it as external test set.

\subsection{Heatmaps and detectors as landmark localisers}
Cephalometric benchmarks fixed mean radial error (MRE) and successful detection rate (SDR) as metrics~\cite{wang2016benchmark} for a fixed set of landmarks, each present once. For an unknown number of points, one channel per landmark type holds several peaks that are decoded as local maxima~\cite{sharan2021point}; CenterNet~\cite{zhou2019objects} supplies the corresponding focal loss and offset vectors between keypoints. Among detector-based approaches, pseudo-box size has been reported as the most influential setting~\cite{kotula2026yoloceph}, and YOLO-Pose regresses keypoints with an instance box~\cite{maji2022yolopose}. In the two direct comparisons closest to ours, heatmap models had the lowest MRE while a YOLOv8 model agreed best with the clinical measurement~\cite{tian2026abl}, and YOLOv8-pose led a top-down HRNet at coarse thresholds but not at the strictest~\cite{banks2026periodontal}. Both confound representation with pipeline design.

\section{Materials and Methods}

\subsection{Development data}
The development set comprises 261 periapical radiographs of teeth during or after root canal treatment. They were obtained from five annotated image sets (34, 41, 69, 54 and 63 images) published by one workspace on Roboflow Universe under a CC~BY~4.0 licence\footnote{\url{https://universe.roboflow.com/abeers-place}, projects \texttt{set-3-zyvxp}, \texttt{set-5-lvc2u}, \texttt{set-6-utnej}, \texttt{set-7-k23us} and \texttt{set-8-8zkto}; exported between June and August 2025.}. The project pages do not state where or when the radiographs were acquired, with which device, who annotated them and with what qualification, or whether consent or ethics approval was obtained for their collection; we could not establish these facts. No patient identifiers, demographic data, acquisition parameters or pixel spacing are available. According to the export records, the images were resized to $640\times640$ by stretching, without preserving the aspect ratio, and no augmentation was applied; all distances are in pixels of this frame and have no physical unit.

Two landmark types are annotated as points: the \emph{root apex} and the \emph{filling end}, the apical end of the radiopaque material in the canal. The annotations do not distinguish completed fillings from master cones or instruments in the canal, and the share of each is not known. There are 526 apices and 532 filling ends; images contain one (90 images), two (83), three (71) or more (15) filled roots. The annotations do not link an apex to its filling end. Reference pairs are derived by minimum-cost one-to-one assignment on Euclidean distance, discarding assignments longer than 100\px; this gives 512 pairs. Each landmark was annotated once.

\textbf{Repeated images.} Because patients cannot be identified, we searched for repeated images in two ways (Table~\ref{tab:dup}). A thumbnail detector correlates z-normalised $32\times32$ thumbnails over the eight flips and quarter-turn rotations. A keypoint detector matches ORB features, with the query as is and mirrored, and flags a pair when at least 25 matches agree with one similarity transform (RANSAC); it is therefore insensitive to mirroring, rotation, scaling and cropping. As a positive control, 60 development images were mirrored, rotated by $17^\circ$, cropped to their central 70\% and rescaled; all 60 were found again among the originals, with no wrong match. Within the development set no two images are identical and none is a mirrored or rotated copy of another. To find repeated exposures of the same tooth we additionally matched all 33\,930 image pairs directly and inspected by eye the 47 pairs with at least 14 consistent matches; eleven pairs were judged to show the same tooth. Together with the thumbnail groups this gives ten same-tooth groups of 24 images; seven lie within one source set and three span two source sets (nine images), so the source sets are not fully separate. The number is a lower bound. Neither detector flagged any development image against the \extN{} images of RCT-PEARL or the 991 of DenPAR~\cite{rasnayaka2025denpar} (at most 5 and 16 consistent matches). The folds of the core comparison keep each group in one fold, in the test part and in the validation part alike; the ablation runs and the external test use earlier folds that were drawn before the groups were known (Section~\ref{sec:history}). The groups are kept together in every bootstrap.

\begin{table}[t]
\caption{Search for repeated images: number of development images flagged. Thumbnail: correlation above 0.9 under any of eight flips and rotations. Keypoint: at least 25 geometrically consistent ORB matches, query as is or mirrored.}
\label{tab:dup}
\centering
\footnotesize
\setlength{\tabcolsep}{3pt}
\begin{tabular}{@{}lrccc@{}}
\toprule
Searched in & Images & Thumbnail & Keypoint & Max.\ matches \\
\midrule
Positive control & 261 & -- & 60 of 60 & -- \\
Development set itself & 261 & 6 & 7 & 58 \\
RCT-PEARL & 1233 & 0 & 0 & 5 \\
DenPAR & 991 & 0 & 0 & 16 \\
\bottomrule
\end{tabular}
\end{table}

\subsection{Heatmap network}
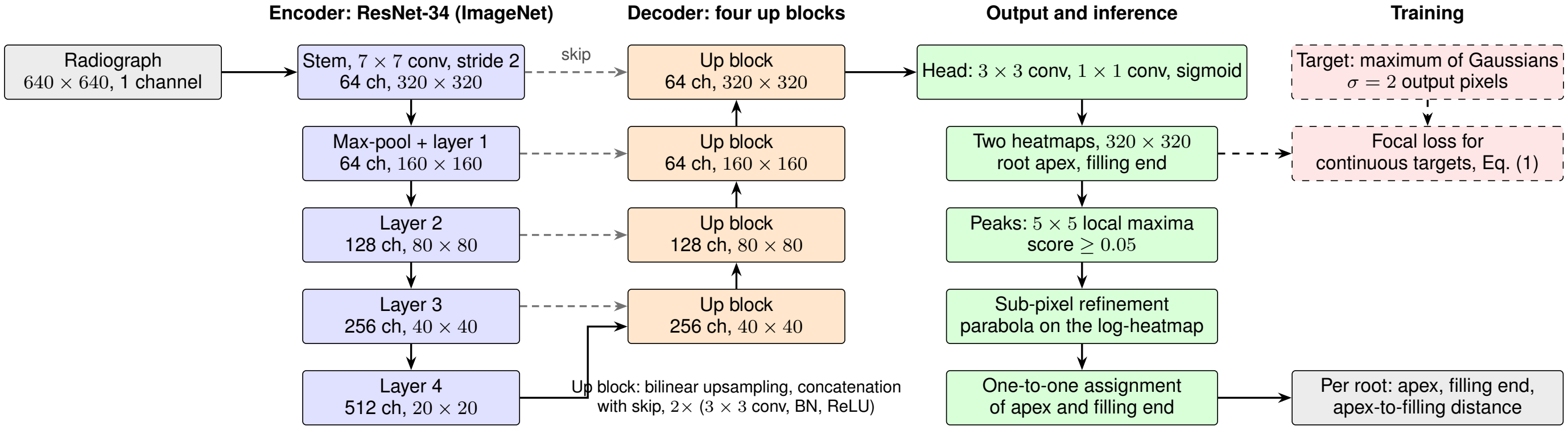
\begin{figure*}[t]
\centering
\resizebox{\textwidth}{!}{%
\begin{tikzpicture}[
  font=\sffamily\footnotesize,
  >={Stealth[length=2mm]},
  blk/.style={draw, rounded corners=1.5pt, minimum height=8mm, minimum width=32mm, align=center, inner sep=2pt},
  enc/.style={blk, fill=blue!12},
  dec/.style={blk, fill=orange!20},
  io/.style={blk, fill=gray!15},
  post/.style={blk, fill=green!15, minimum width=40mm},
  trn/.style={blk, fill=red!10, dashed, minimum width=40mm},
  flow/.style={->, thick},
  skip/.style={->, thick, densely dashed, draw=black!55},
  ttl/.style={font=\sffamily\footnotesize\bfseries}
]
\node[io] (in) at (-4.4,0) {Radiograph\\$640\times640$, 1 channel};
\node[ttl] at (0,0.85) {Encoder: ResNet-34 (ImageNet)};
\node[enc] (e0) at (0,0)    {Stem, $7\times7$ conv, stride 2\\64 ch, $320\times320$};
\node[enc] (e1) at (0,-1.2) {Max-pool + layer 1\\64 ch, $160\times160$};
\node[enc] (e2) at (0,-2.4) {Layer 2\\128 ch, $80\times80$};
\node[enc] (e3) at (0,-3.6) {Layer 3\\256 ch, $40\times40$};
\node[enc] (e4) at (0,-4.8) {Layer 4\\512 ch, $20\times20$};
\node[ttl] at (4.8,0.85) {Decoder: four up blocks};
\node[dec] (d0) at (4.8,0)    {Up block\\64 ch, $320\times320$};
\node[dec] (d1) at (4.8,-1.2) {Up block\\64 ch, $160\times160$};
\node[dec] (d2) at (4.8,-2.4) {Up block\\128 ch, $80\times80$};
\node[dec] (d3) at (4.8,-3.6) {Up block\\256 ch, $40\times40$};
\node[align=center, font=\sffamily\scriptsize] at (4.8,-4.8) {Up block: bilinear upsampling, concatenation\\with skip, $2\times$ ($3\times3$ conv, BN, ReLU)};
\node[ttl] at (9.9,0.85) {Output and inference};
\node[post] (hd) at (9.9,0)    {Head: $3\times3$ conv, $1\times1$ conv, sigmoid};
\node[post] (hm) at (9.9,-1.2) {Two heatmaps, $320\times320$\\root apex, filling end};
\node[post] (pk) at (9.9,-2.4) {Peaks: $5\times5$ local maxima\\score $\geq 0.05$};
\node[post] (rf) at (9.9,-3.6) {Sub-pixel refinement\\parabola on the log-heatmap};
\node[post] (pr) at (9.9,-4.8) {One-to-one assignment\\of apex and filling end};
\node[io, minimum width=40mm] (out) at (15.0,-4.8) {Per root: apex, filling end,\\apex-to-filling distance};
\node[ttl] at (15.0,0.85) {Training};
\node[trn] (tg) at (15.0,0)    {Target: maximum of Gaussians\\$\sigma=2$ output pixels};
\node[trn] (ls) at (15.0,-1.2) {Focal loss for\\continuous targets, Eq.~(1)};
\draw[flow] (in) -- (e0);
\draw[flow] (e0) -- (e1);
\draw[flow] (e1) -- (e2);
\draw[flow] (e2) -- (e3);
\draw[flow] (e3) -- (e4);
\draw[flow] (e4.east) -- ++(1.0,0) |- ([yshift=-1.5mm]d3.west);
\draw[flow] (d3) -- (d2);
\draw[flow] (d2) -- (d1);
\draw[flow] (d1) -- (d0);
\draw[skip] ([yshift=1.5mm]e3.east) -- ([yshift=1.5mm]d3.west);
\draw[skip] (e2) -- (d2);
\draw[skip] (e1) -- (d1);
\draw[skip] (e0) -- node[above, font=\sffamily\scriptsize, text=black!70] {skip} (d0);
\draw[flow] (d0) -- (hd);
\draw[flow] (hd) -- (hm);
\draw[flow] (hm) -- (pk);
\draw[flow] (pk) -- (rf);
\draw[flow] (rf) -- (pr);
\draw[flow] (pr) -- (out);
\draw[flow, dashed] (tg) -- (ls);
\draw[flow, dashed] (hm) -- (ls);
\end{tikzpicture}}
\caption{Heatmap network. A ResNet-34 encoder and a U-Net decoder with skip connections (dashed grey) produce one heatmap per landmark type at half the input resolution. At inference, peaks are extracted, refined to sub-pixel position and paired into roots. Dashed boxes: training only. The ablations replace the encoder by ResNet-50, add an offset head for pairing, or average heatmaps over four flips.}
\label{fig:arch}
\end{figure*}

The network (Fig.~\ref{fig:arch}) is a U-Net-style encoder--decoder~\cite{ronneberger2015unet} with an ImageNet-pre-trained ResNet-34 encoder~\cite{he2016resnet} and an output at half the input resolution, with one channel per landmark type (24.5 million parameters). The target for a type is the pixel-wise maximum of Gaussians ($\sigma=2$ output pixels) centred on its landmarks. With $P$ the sigmoid output and $Y$ the target, the loss is a focal loss for continuous targets~\cite{zhou2019objects},
\begin{equation}
\mathcal{L}=\frac{1}{N}\sum_{c,i,j}\bigl|Y_{cij}-P_{cij}\bigr|^{2}\,\mathrm{BCE}\bigl(P_{cij},Y_{cij}\bigr),
\end{equation}
with $N$ the number of landmarks in the batch. Candidates are local maxima of a $5\times5$ neighbourhood with score at least 0.05, refined to sub-pixel position by a parabola fitted to the log-heatmap. Training uses AdamW (learning rate $3\times10^{-4}$ for the decoder, $10^{-4}$ for the encoder, weight decay $10^{-4}$, warm-up and cosine decay), batch size 8, at most 150 epochs with early stopping after 40 epochs without improvement, and geometric (rotation $\pm20^\circ$, scale 0.85--1.15, translation, flips) and photometric augmentation.

Three variants are evaluated as ablations. A \emph{pairing head} regresses, around each filling end, the offset to its apex~\cite{zhou2019objects}; at inference a filling end proposes an apex that snaps to an apex peak within 12\px. A \emph{ResNet-50 encoder} replaces ResNet-34 under the same decoder (32.6 million parameters). \emph{Test-time augmentation} (TTA) averages heatmaps over four flips. The reference method of the comparison is the plain ResNet-34 network without TTA.

\subsection{YOLO baselines}
All baselines use Ultralytics with COCO-pre-trained weights~\cite{jocher2024yolo11}: version 8.4.215 in the core comparison and in the leave-one-source-out run; the ablation runs used 8.4.211 in their first two repeats and 8.4.215 in the others. For \emph{pseudo-box detection} each landmark is a two-class object with a square box of side $s$; the prediction is the box centre. We vary $s\in\{16,32,64\}$\px{} with YOLO11n and the detector at $s=32$ (YOLOv8n, 3.1 million parameters; YOLOv8s, YOLO11n, YOLO11s and YOLO11m, about 11, 3, 9 and 20 million). \emph{YOLO11n-pose}~\cite{maji2022yolopose} (2.7 million) is trained with one instance per root whose two keypoints are the filling end and the apex. Training runs for up to 150 epochs (patience 40, batch 16, input 640) with the default augmentation and the same rotation and flip settings as the heatmap network. The NMS IoU threshold is selected per fold from $\{0.3,0.5,0.7\}$ on validation data. For YOLOv8n, the strongest baseline, three further settings are tested: training without mosaic augmentation, training and inference at 960\px{} input, and the library's test-time augmentation.

\subsection{Evaluation protocol}
\textbf{Splits.} Five folds, stratified by source set, with the images of a same-tooth group assigned as a unit; each fold is the test set once, 15\% of the remainder is the validation part (checkpoint, score threshold, NMS threshold), the rest (about 177 images) is for training. The \emph{core comparison} repeats this five times with different seeds (fold assignment, initialisation, data order) for four methods: the heatmap network with and without TTA, YOLOv8n and YOLO11n-pose. Within a repeat all methods use identical splits. The other configurations (\emph{ablations}) were run earlier, in two or three repeats, on folds drawn in the same way but without grouping; each is compared with the reference network trained on those same folds, and their rows are marked in Tables~\ref{tab:main}--\ref{tab:cls}. Absolute values of marked and unmarked rows come from different fold assignments and are not directly comparable. In a further run the five source sets serve as folds, so that each model is tested on a source set it has not seen (leave-one-source-out; core methods, one seed).

\textbf{Metrics.} Predictions above the threshold are matched one-to-one to annotations of the same type by minimum total distance; a match is valid within a radius $r$. We report precision, recall and F1, and MRE and median radial error (MedRE) of matched points. A predicted pair matches a reference pair if both points are within $r$; we report pair F1 and the mean absolute error of the apex-to-filling distance over matched pairs. Methods without native pairs are paired by the rule that defines the reference pairs. Values are means over the repeats in which a method was run.

\textbf{Choice of radius.} The protocol was fixed with $r=20$\px. After seeing those results we added $r\in\{4,6,8,10,12,16\}$\px, because a single radius hides where a difference arises; these analyses are therefore post hoc. Operating points were selected at 20\px{} for every method and not re-tuned per radius. The 20\px{} radius is generous for this task: the median annotated apex-to-filling distance is 21.6\px{} and 47\% of the distances are at most 20\px, so a prediction can count as detected while lying as far from the annotation as the quantity to be measured. We keep it as the pre-specified radius and treat the results at 4 and 8\px{} as the ones relevant to measurement.

\textbf{Statistics.} Confidence intervals are percentile intervals from 10\,000 bootstrap resamples of images; the images of a same-tooth group (Section~III-A) are resampled together, as are all repeats of an image. Each method is compared with the reference by the bootstrap distribution of the paired difference over the repeats that both share, and two-sided $p$-values are Holm-adjusted across the comparisons of a metric and radius within each such set of repeats (Table~\ref{tab:diff}). This bootstrap reflects sampling of images, not variation between training runs; for configurations with two or three repeats, run-to-run variation is not estimated.

\textbf{Primary comparison.} For the heatmap network against YOLOv8n, both run in five repeats, the five repeats are resampled together with the images (two-level bootstrap), and $p$-values are adjusted across all 18 tests made for this comparison (point, apex, filling-end and pair F1 at four radii, MRE and length error). These intervals and $p$-values are the ones given for this comparison in the abstract, in the text and in the marked row of Table~\ref{tab:diff}. The standard deviation over repeats is reported in addition.

\textbf{Further analyses.} Average precision is the area under the precision--recall curve of all candidates ranked by score, matched greedily in score order. Agreement of the predicted apex-to-filling distance with the annotation is analysed by the Bland--Altman method for repeated measurements, with variance components between roots and between repeats of a root from a one-way analysis of variance and bootstrap intervals for the limits. Subgroup results carry bootstrap intervals over the images of the subgroup.

\subsection{Development history}
\label{sec:history}The heatmap pipeline was developed on these 261 images through several earlier versions, with cross-validated results in view; the YOLO baselines were run at the settings above without a comparable search. The configuration reported here was fixed before the reported runs, and no test fold was used to choose a threshold or checkpoint, but the internal results favour the heatmap network to an unknown degree. This is one reason for the external test. The study was run in three stages. Two repeats of all configurations came first; repeats three to five of the core methods, the ResNet-50 encoder and the additional YOLOv8n settings were added after those had been analysed, to estimate run-to-run variation and to give the strongest baseline a tuning effort of its own. A search for repeated exposures then showed that same-tooth groups were divided between folds, and two versions of the detector library had been used. The four core methods were therefore trained again, in five repeats with grouped folds and one library version; these runs are the core comparison reported here. The earlier core runs are reported alongside them in Section~\ref{sec:robust}, and the ablations still rest on the earlier runs.

\subsection{External test}
RCT-PEARL~\cite{rasnayake2026rctpearl} contains periapical radiographs of root-filled teeth from a different institution, with a polygon per filling, a keypoint per root apex and a filling-length label (correct, under-filled, over-filled). After removing 78 byte-identical copies, \extN{} images remain (\extApexN{} apices). The dataset has no filling-end point; we derive one per filling as the end of the polygon's longest axis nearer to its matched apex (\extTipN{} points), so the external filling-end reference is coarser than a point annotation. Images are resized to $640\times640$ as in development. Fold models are applied without adaptation or TTA, each at its own validation thresholds, to the same resized images; we report the mean over models, with a bootstrap over images. For each of the three methods the models are the twenty-five fold models of the five repeats of the core comparison, so that the methods are compared on models trained with the same seeds and the same splits, and the external test uses the models of Table~\ref{tab:main}. Differences between methods use a paired bootstrap over the external images with the models held fixed; these intervals therefore describe the sampling of images and not the variation between training runs. As a test of use, we screen for under-filling end to end: a root is flagged when it is recovered as a pair within 20\px{} and its predicted distance, in original image pixels, exceeds a threshold; a root that is not recovered counts as not flagged. The threshold is the one that best separates under-filled from correct fillings on the reference distances (Youden index) of a random half of the images, and sensitivity and false-flag rate are computed on the other half; we report means over 200 such splits. Thresholds in pixels are a makeshift, since the dataset has no pixel spacing. Errors are also given in original image pixels, which undoes the stretching but is still no physical unit.

\section{Results}

\subsection{Detection depends on the matching radius}
\begin{figure}[t]
\centering
\includegraphics[width=\columnwidth]{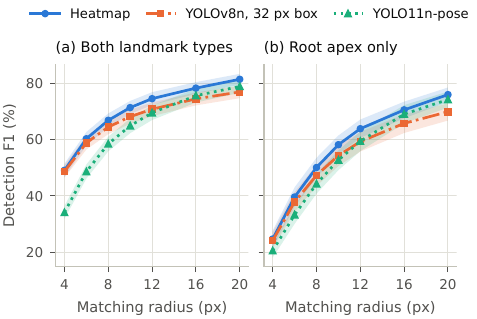}
\caption{Detection F1 against the matching radius, with 95\% bootstrap bands, for the reference heatmap network, the best box detector and the pose model.}
\label{fig:radius}
\end{figure}

\begin{figure}[t]
\centering
\includegraphics[width=\columnwidth]{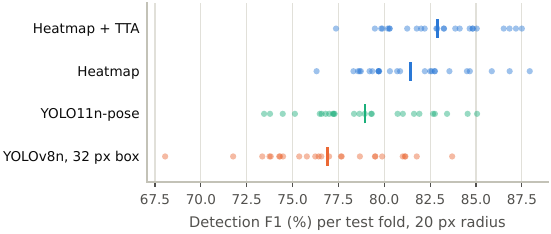}
\caption{Detection F1 of each test fold of the core comparison (five folds in each of five repeats) at a 20\px{} radius. Vertical bar: mean.}
\label{fig:folds}
\end{figure}

Table~\ref{tab:main} and Fig.~\ref{fig:radius} give the main result. The lead of the heatmap network over YOLOv8n with 32\px{} boxes shrinks as the matching radius tightens. At the pre-specified radius of 20\px{} the heatmap network reaches 81.4\% (CI 79.5--83.3) and YOLOv8n 76.9\%; the difference of 4.5 points is significant (CI 2.8--6.3, $p=0.002$) and holds in 24 of 25 test folds (Fig.~\ref{fig:folds}). At 10\px{} it is 3.2 (CI 1.5--4.9, $p=0.008$). At 8\px{} F1 is 66.9\% and 64.5\%: the interval of the difference of 2.4 excludes zero (0.5--4.3), but this is one of 18 tests of the comparison and it does not survive adjustment ($p=0.19$; unadjusted 0.019; Table~\ref{tab:diff}); the heatmap network is ahead in 20 of 25 test folds. At 4\px{} the two do not differ (49.1\% and 48.7\%; difference 0.4, CI $-1.5$ to $2.4$). An advantage at the radii relevant to measurement is thus not established, and none is visible at 4\px.

\textbf{Variation between training runs.} Across the five repeats F1 at 20\px{} has a standard deviation of 0.9 points for the heatmap network (80.1--82.3\%) and 0.8 for YOLOv8n (76.2--78.3\%). The paired difference is positive in every repeat at 20\px{} (mean 4.5, SD 1.2) and at 8\px{} (mean 2.4, SD 1.4). Resampling images alone gives narrower intervals for the difference (3.3--5.7 at 20\px, 1.1--3.7 at 8\px); the intervals of the single methods barely change when repeats are resampled as well (heatmap network 79.3--83.6\% at 20\px). Five repeats nevertheless do not fix the difference at 8\px: an earlier set of five repeats gave 0.3 (Section~\ref{sec:robust}).

The other configurations were run on the earlier folds and are compared with the reference trained on those folds (marked rows of Table~\ref{tab:diff}). There the heatmap network is significantly better at every radius than YOLO11m and the 64\px{} detector; against YOLO11n and YOLO11s with 32\px{} boxes the difference is significant only from 10 or 20\px. In the core comparison the pose model is worse by a wide margin at strict radii (F1 at 4\px: 34.1\% against 49.1\%). The detector configurations span 7 points of F1 at 20\px{} (72.0--79.0\%), more than the difference between the heatmap network and YOLOv8n.

\begin{table*}[t]
\caption{Point-level results on the development set (261 images; five-fold cross-validation; pixels of the $640\times640$ frame). Rep.: number of repeats averaged. Unmarked rows: core comparison (folds keep same-tooth groups together; one library version). $^\ddagger$Earlier runs on folds that did not keep same-tooth groups together (2: repeats 1--2; 3: repeats 3--5); these rows are compared with the reference trained on the same folds (Table~\ref{tab:diff}), whose F1 at 20\px{} was 82.1\% (repeats 1--2) and 80.9\% (repeats 3--5), and not with the bold row. P, R, MRE and MedRE at a 20\px{} matching radius. Brackets: 95\% CI from a bootstrap over images with same-tooth groups kept together. Rows marked TTA use test-time augmentation. Bold: reference method.}
\label{tab:main}
\centering
\footnotesize
\setlength{\tabcolsep}{4.5pt}
\begin{tabular}{@{}lccccccccc@{}}
\toprule
 & & & & \multicolumn{4}{c}{F1 (\%) at matching radius} & & \\
\cmidrule(lr){5-8}
Method & Rep. & P & R & 20\px & 10\px & 8\px & 4\px & MRE & MedRE \\
\midrule
Heatmap + TTA & 5 & 85.8 & 80.2 & 82.9 [80.9, 84.8] & 73.6 & 69.6 [67.2, 72.1] & 51.8 & 4.40 & 2.78 \\
Heatmap + pairing head + TTA$^\ddagger$ & 2 & 84.1 & 82.1 & 83.1 [80.9, 85.2] & 72.1 & 68.4 [65.7, 71.1] & 50.7 & 4.57 & 2.95 \\
Heatmap, ResNet-50 + TTA$^\ddagger$ & 3 & 84.3 & 80.4 & 82.3 [80.3, 84.3] & 73.9 & 70.4 [68.0, 72.7] & 52.4 & 4.21 & 2.78 \\
YOLOv8n, 32\px{} box + TTA$^\ddagger$ & 3 & 78.8 & 77.8 & 78.3 [76.1, 80.5] & 69.1 & 65.4 [63.0, 67.9] & 48.1 & 4.52 & 2.99 \\
\midrule
\textbf{Heatmap (reference)} & \textbf{5} & \textbf{85.1} & \textbf{78.1} & \textbf{81.4 [79.5, 83.3]} & \textbf{71.4} & \textbf{66.9 [64.5, 69.3]} & \textbf{49.1} & \textbf{4.64} & \textbf{3.02} \\
Heatmap + pairing head$^\ddagger$ & 2 & 83.9 & 81.0 & 82.4 [80.2, 84.7] & 70.7 & 65.4 [62.6, 68.2] & 49.4 & 4.91 & 3.09 \\
Heatmap, ResNet-50$^\ddagger$ & 3 & 82.3 & 78.4 & 80.3 [78.3, 82.3] & 71.1 & 66.9 [64.5, 69.3] & 50.4 & 4.38 & 2.84 \\
\midrule
YOLOv8n, 32\px{} box & 5 & 79.2 & 74.8 & 76.9 [74.7, 79.1] & 68.2 & 64.5 [61.9, 67.0] & 48.7 & 4.39 & 2.79 \\
YOLOv8n, 32\px{} box, no mosaic$^\ddagger$ & 3 & 81.7 & 76.5 & 79.0 [76.8, 81.1] & 70.3 & 66.7 [64.1, 69.3] & 49.9 & 4.38 & 2.80 \\
YOLOv8n, 32\px{} box, 960 input$^\ddagger$ & 3 & 79.1 & 69.3 & 73.9 [71.6, 76.1] & 65.8 & 62.7 [60.3, 65.3] & 48.2 & 4.20 & 2.52 \\
YOLOv8s, 32\px{} box$^\ddagger$ & 3 & 80.2 & 74.5 & 77.2 [75.1, 79.3] & 69.0 & 65.4 [63.0, 67.7] & 49.8 & 4.26 & 2.71 \\
YOLO11n, 16\px{} box$^\ddagger$ & 2 & 77.7 & 69.6 & 73.4 [71.2, 75.6] & 66.2 & 63.1 [60.8, 65.4] & 49.7 & 4.02 & 2.55 \\
YOLO11n, 32\px{} box$^\ddagger$ & 2 & 78.3 & 75.3 & 76.8 [74.6, 79.0] & 67.9 & 64.5 [62.2, 67.0] & 48.9 & 4.39 & 2.84 \\
YOLO11n, 64\px{} box$^\ddagger$ & 2 & 80.2 & 73.7 & 76.8 [74.7, 79.0] & 66.8 & 62.7 [60.1, 65.4] & 46.3 & 4.61 & 3.02 \\
YOLO11s, 32\px{} box$^\ddagger$ & 2 & 80.5 & 75.6 & 77.9 [75.8, 80.1] & 69.0 & 65.3 [62.7, 67.9] & 47.7 & 4.39 & 2.84 \\
YOLO11m, 32\px{} box$^\ddagger$ & 2 & 75.6 & 68.7 & 72.0 [69.4, 74.4] & 62.6 & 58.0 [55.6, 60.5] & 43.2 & 4.64 & 2.94 \\
YOLO11n-pose & 5 & 82.8 & 75.3 & 78.9 [76.6, 81.2] & 64.9 & 58.5 [55.8, 61.0] & 34.1 & 5.96 & 4.62 \\
\bottomrule
\end{tabular}
\end{table*}

\begin{table*}[t]
\caption{Paired differences in F1, reference minus the listed method, at four matching radii, over the repeats that both share (Rep.): difference [95\% CI], Holm-adjusted $p$ (10\,000 resamples; values below 0.001 shown as 0.001; adjustment within each set of repeats). Positive values favour the reference. $^\dagger$Primary comparison: two-level bootstrap over images and repeats, $p$ adjusted across all 18 tests of this comparison. $^\ddagger$Earlier runs on ungrouped folds; reference trained on the same folds.}
\label{tab:diff}
\centering
\footnotesize
\setlength{\tabcolsep}{2.4pt}
\resizebox{\textwidth}{!}{%
\begin{tabular}{@{}lcllll@{}}
\toprule
Compared method & Rep. & $\Delta$F1 at 20\px & $\Delta$F1 at 10\px & $\Delta$F1 at 8\px & $\Delta$F1 at 4\px \\
\midrule
Heatmap + TTA & 5 & $-1.5$ [$-2.2$, $-0.8$], 0.001 & $-2.2$ [$-3.0$, $-1.4$], 0.001 & $-2.8$ [$-3.7$, $-1.9$], 0.001 & $-2.7$ [$-3.7$, $-1.7$], 0.001 \\
Heatmap + pairing head + TTA$^\ddagger$ & 2 & $-1.0$ [$-2.3$, $+0.3$], 0.24 & $-1.0$ [$-2.5$, $+0.5$], 0.55 & $-2.1$ [$-3.6$, $-0.7$], 0.022 & $-0.5$ [$-2.2$, $+1.2$], 1.0 \\
Heatmap, ResNet-50 + TTA$^\ddagger$ & 3 & $-1.4$ [$-2.6$, $-0.2$], 0.081 & $-2.8$ [$-4.3$, $-1.2$], 0.002 & $-4.0$ [$-5.6$, $-2.3$], 0.001 & $-4.0$ [$-5.8$, $-2.3$], 0.001 \\
YOLOv8n, 32\px{} box + TTA$^\ddagger$ & 3 & $+2.6$ [$+1.3$, $+4.0$], 0.002 & $+2.0$ [$+0.5$, $+3.6$], 0.056 & $+0.9$ [$-0.7$, $+2.6$], 1.0 & $+0.3$ [$-1.5$, $+2.1$], 1.0 \\
\midrule
Heatmap + pairing head$^\ddagger$ & 2 & $-0.4$ [$-1.7$, $+1.0$], 0.58 & $+0.5$ [$-1.1$, $+2.0$], 0.56 & $+0.9$ [$-0.6$, $+2.4$], 0.73 & $+0.8$ [$-0.9$, $+2.4$], 1.0 \\
Heatmap, ResNet-50$^\ddagger$ & 3 & $+0.6$ [$-0.6$, $+1.8$], 0.47 & $0.0$ [$-1.5$, $+1.5$], 1.0 & $-0.6$ [$-2.1$, $+0.9$], 1.0 & $-2.0$ [$-3.6$, $-0.4$], 0.074 \\
\midrule
YOLOv8n, 32\px{} box$^\dagger$ & 5 & $+4.5$ [$+2.8$, $+6.3$], 0.002 & $+3.2$ [$+1.5$, $+4.9$], 0.008 & $+2.4$ [$+0.5$, $+4.3$], 0.19 & $+0.4$ [$-1.5$, $+2.4$], 1.0 \\
YOLOv8n, 32\px{} box, no mosaic$^\ddagger$ & 3 & $+2.0$ [$+0.7$, $+3.3$], 0.014 & $+0.8$ [$-0.7$, $+2.4$], 0.57 & $-0.4$ [$-1.9$, $+1.2$], 1.0 & $-1.6$ [$-3.4$, $+0.3$], 0.49 \\
YOLOv8n, 32\px{} box, 960 input$^\ddagger$ & 3 & $+7.0$ [$+5.4$, $+8.6$], 0.001 & $+5.3$ [$+3.6$, $+7.0$], 0.001 & $+3.6$ [$+1.9$, $+5.4$], 0.001 & $+0.1$ [$-1.6$, $+1.8$], 1.0 \\
YOLOv8s, 32\px{} box$^\ddagger$ & 3 & $+3.7$ [$+2.2$, $+5.2$], 0.001 & $+2.1$ [$+0.4$, $+3.7$], 0.056 & $+1.0$ [$-0.7$, $+2.8$], 1.0 & $-1.4$ [$-3.3$, $+0.4$], 0.51 \\
YOLO11n, 16\px{} box$^\ddagger$ & 2 & $+8.7$ [$+7.1$, $+10.2$], 0.001 & $+4.9$ [$+3.0$, $+6.8$], 0.001 & $+3.2$ [$+1.2$, $+5.2$], 0.010 & $+0.5$ [$-1.6$, $+2.5$], 1.0 \\
YOLO11n, 32\px{} box$^\ddagger$ & 2 & $+5.3$ [$+3.6$, $+6.9$], 0.001 & $+3.2$ [$+1.3$, $+5.2$], 0.003 & $+1.7$ [$-0.3$, $+3.7$], 0.33 & $+1.3$ [$-0.8$, $+3.4$], 1.0 \\
YOLO11n, 64\px{} box$^\ddagger$ & 2 & $+5.2$ [$+3.6$, $+6.8$], 0.001 & $+4.3$ [$+2.3$, $+6.2$], 0.001 & $+3.5$ [$+1.5$, $+5.5$], 0.010 & $+3.9$ [$+1.8$, $+6.0$], 0.002 \\
YOLO11s, 32\px{} box$^\ddagger$ & 2 & $+4.2$ [$+2.5$, $+5.7$], 0.001 & $+2.1$ [$+0.2$, $+4.0$], 0.12 & $+1.0$ [$-1.0$, $+3.0$], 0.73 & $+2.5$ [$+0.3$, $+4.5$], 0.12 \\
YOLO11m, 32\px{} box$^\ddagger$ & 2 & $+10.1$ [$+8.3$, $+11.9$], 0.001 & $+8.5$ [$+6.4$, $+10.7$], 0.001 & $+8.2$ [$+6.0$, $+10.4$], 0.001 & $+7.0$ [$+4.8$, $+9.2$], 0.001 \\
YOLO11n-pose & 5 & $+2.5$ [$+1.0$, $+4.1$], 0.002 & $+6.5$ [$+4.7$, $+8.3$], 0.001 & $+8.4$ [$+6.6$, $+10.2$], 0.001 & $+15.0$ [$+12.8$, $+17.1$], 0.001 \\
\bottomrule
\end{tabular}}
\end{table*}

\subsection{The apex is the difficult landmark}
\begin{figure}[t]
\centering
\includegraphics[width=\columnwidth]{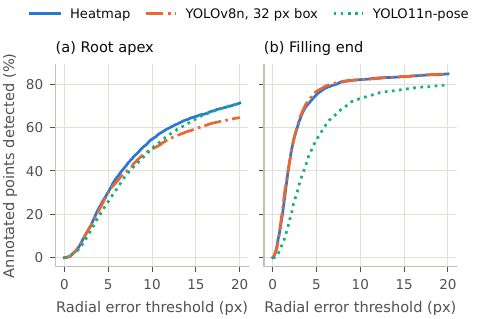}
\caption{Percentage of annotated landmarks detected within a given radial error (mean of five repeats).}
\label{fig:sdr}
\end{figure}

\begin{figure}[t]
\centering
\includegraphics[width=\columnwidth]{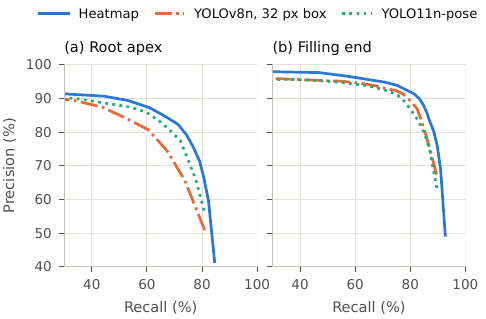}
\caption{Precision--recall curves per landmark type (score threshold swept; 20\px{} radius; mean of five repeats).}
\label{fig:pr}
\end{figure}

\begin{figure*}[t]
\centering
\includegraphics[width=\textwidth]{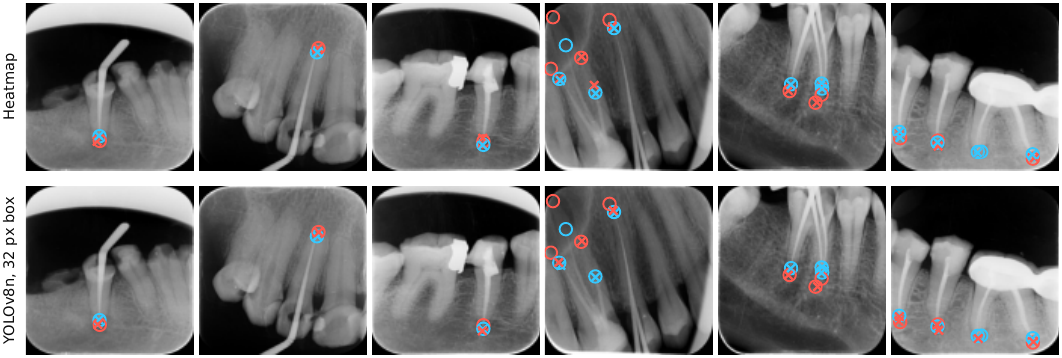}
\caption{Predictions on six test images drawn at random (three with one root, three with at least three). Circles: annotations; crosses: predictions; red: root apex; blue: filling end.}
\label{fig:qual}
\end{figure*}

For every method the filling end is detected far more reliably than the apex (Table~\ref{tab:cls}): 86.6\% against 76.0\% F1 for the heatmap network at 20\px, and 82.7\% against 50.1\% at 8\px. Mean radial errors of matched points are 2.67 and 7.00\px. The difference between heatmap network and YOLOv8n at 20\px{} is larger for the apex (6.1 points, CI 3.4--9.0, $p=0.002$) than for the filling end (3.4, CI 1.5--5.2, $p=0.003$); at 8\px{} neither is significant after adjustment (2.8, CI 0.0 to 5.5; 2.9, CI 0.7 to 5.1). Figure~\ref{fig:sdr} shows the fraction of annotated points detected within a given error. The filling-end curves of the two methods coincide, so the two find the same share of annotated filling ends and the difference in filling-end F1 comes from the detector's additional false predictions (overall precision 79.2\% against 85.1\%); the apex curves separate beyond about 6\px. Precision--recall curves obtained by sweeping the score threshold (Fig.~\ref{fig:pr}) show that the pattern at 20\px{} does not depend on the operating point. Figure~\ref{fig:qual} shows predictions on randomly drawn test images.

\textbf{Average precision.} Ranking all candidates by score, without an operating point, gives an average precision at 20\px{} of 74.1\% (CI 70.5--77.9) for the apex with the heatmap network, 71.7\% (68.0--75.6) with YOLOv8n and 72.0\% (68.4--75.6) with the pose model; for the filling end the values are 88.4\%, 86.2\% and 85.7\%. At 8\px{} the apex values are 35.7\% (31.7--40.1), 38.7\% (34.5--43.2) and 30.3\%: by this measure the detector is not behind the heatmap network at the strict radius, although its F1 at the selected operating point is lower.

\textbf{Is the apex inferred from the filling end?} Many fillings end close to the apex, so a model could place the apex next to the filling end without locating it. Table~\ref{tab:trivial} tests this shortcut. Taking the filling end as the apex, with or without the mean offset observed in the training folds, gives an apex F1 of 42--46\% at 20\px{} and 16--18\% at 8\px, even when the annotated filling end is used; the learned models reach 70--76\% and 47--50\%. The models thus locate the apex from image content. The shortcut is not without influence, however, as the analysis by annotated distance shows (Section~\ref{sec:dist}).

\begin{table}[t]
\caption{Apex detection by the learned models and by trivial rules that place the apex at the filling end (five repeats; F1 in \%, MRE in pixels at 20\px). Offset: mean apex-minus-filling-end vector of the training folds.}
\label{tab:trivial}
\centering
\footnotesize
\setlength{\tabcolsep}{3pt}
\begin{tabular}{@{}lccc@{}}
\toprule
Apex predicted as & F1, 20\px & F1, 8\px & MRE \\
\midrule
Heatmap network (learned) & 76.0 & 50.1 & 7.00 \\
YOLOv8n (learned) & 69.9 & 47.3 & 6.77 \\
\midrule
Predicted filling end & 42.2 & 17.8 & 10.32 \\
Predicted filling end + offset & 42.6 & 16.5 & 10.52 \\
Annotated filling end & 45.9 & 17.4 & 10.79 \\
Annotated filling end + offset & 44.5 & 16.0 & 10.68 \\
\bottomrule
\end{tabular}
\end{table}

\begin{table}[t]
\caption{Results per landmark type and per pair (repeats and marks as in Table~\ref{tab:main}). F1 in \% at 20 and 8\px{} radius; pair F1 and length error (mean absolute error of the apex-to-filling distance over matched pairs, in pixels) at 20\px.}
\label{tab:cls}
\centering
\footnotesize
\setlength{\tabcolsep}{3pt}
\begin{tabular}{@{}lcccccc@{}}
\toprule
 & \multicolumn{2}{c}{Apex F1} & \multicolumn{2}{c}{Filling-end F1} & \multicolumn{2}{c}{Pair} \\
\cmidrule(lr){2-3}\cmidrule(lr){4-5}\cmidrule(l){6-7}
Method & 20 & 8 & 20 & 8 & F1 & Len.\ err. \\
\midrule
Heatmap + TTA & 77.6 & 53.5 & 87.8 & 84.7 & 74.4 & 5.26 \\
Heatmap + pairing + TTA$^\ddagger$ & 79.0 & 53.0 & 87.3 & 84.3 & 75.6 & 5.26 \\
Heatmap, ResNet-50 + TTA$^\ddagger$ & 75.7 & 54.6 & 88.5 & 85.1 & 73.5 & 5.06 \\
YOLOv8n, 32\px + TTA$^\ddagger$ & 72.1 & 48.5 & 83.8 & 80.6 & 69.4 & 5.40 \\
\midrule
\textbf{Heatmap (reference)} & \textbf{76.0} & \textbf{50.1} & \textbf{86.6} & \textbf{82.7} & \textbf{72.2} & \textbf{5.27} \\
Heatmap + pairing head$^\ddagger$ & 78.2 & 48.5 & 86.8 & 83.0 & 74.1 & 5.44 \\
Heatmap, ResNet-50$^\ddagger$ & 74.3 & 49.9 & 86.0 & 82.9 & 70.2 & 5.12 \\
\midrule
YOLOv8n, 32\px & 69.9 & 47.3 & 83.2 & 79.8 & 66.7 & 5.04 \\
YOLOv8n, 32\px, no mosaic$^\ddagger$ & 72.5 & 50.9 & 84.8 & 81.1 & 68.7 & 5.01 \\
YOLOv8n, 32\px, 960 input$^\ddagger$ & 64.8 & 44.5 & 81.4 & 78.0 & 61.0 & 5.14 \\
YOLOv8s, 32\px$^\ddagger$ & 69.4 & 47.8 & 84.3 & 81.4 & 67.2 & 5.04 \\
YOLO11n, 16\px$^\ddagger$ & 61.7 & 42.0 & 82.9 & 80.2 & 59.3 & 5.26 \\
YOLO11n, 32\px$^\ddagger$ & 69.0 & 47.0 & 83.7 & 80.3 & 64.2 & 5.26 \\
YOLO11n, 64\px$^\ddagger$ & 69.5 & 45.4 & 83.6 & 79.0 & 65.2 & 5.12 \\
YOLO11s, 32\px$^\ddagger$ & 70.5 & 47.5 & 84.5 & 81.3 & 68.6 & 5.29 \\
YOLO11m, 32\px$^\ddagger$ & 61.6 & 35.7 & 80.5 & 76.4 & 60.1 & 5.65 \\
YOLO11n-pose & 74.2 & 44.3 & 83.5 & 72.5 & 72.3 & 6.22 \\
\bottomrule
\end{tabular}
\end{table}

\subsection{Localisation and the apex-to-filling distance}
\label{sec:dist}
Over matched points at 20\px{} the MRE of the heatmap network and of YOLOv8n does not differ significantly (4.64 vs.\ 4.39\px; difference 0.25, CI $-0.02$ to $0.52$). The comparison is conditional on detection, so a method that also matches distant points raises its own mean; median errors are 3.02 and 2.79\px. The pose model is the least precise (MRE 5.96\px, MedRE 4.62\px; filling-end F1 at 8\px{} 72.5\% against 76--85\% for all other methods).

\begin{figure}[t]
\centering
\includegraphics[width=\columnwidth]{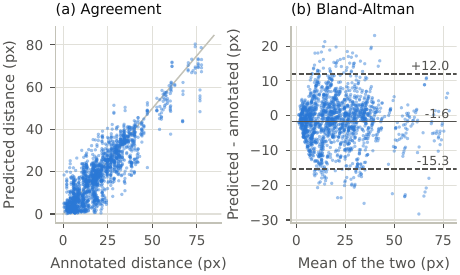}
\caption{Apex-to-filling distance for the heatmap network over matched pairs of all five repeats. Lines in (b): bias and 95\% limits of agreement from the repeated-measures analysis.}
\label{fig:len}
\end{figure}

The heatmap network reaches a pair F1 of 72.2\% at 20\px{} against 66.7\% for YOLOv8n (difference 5.6, CI 2.8--8.3, $p=0.002$); the pose model, which predicts pairs natively, equals the heatmap network (72.3\%). At 8\px{} the pair F1 of heatmap network and YOLOv8n does not differ significantly (1.8, CI $-1.2$ to $4.8$). For matched pairs the error of the apex-to-filling distance is the same for the heatmap network and all box detectors (5.0--5.7\px) and higher for the pose model (6.22\px, adjusted $p=0.001$). For the heatmap network, 423 of the 512 annotated roots were recovered in at least one repeat, 223 in all five and 89 in none. Treating the repeats as repeated measurements of a root (1684 observations, Fig.~\ref{fig:len}), the bias of the predicted distance is $-1.6$\px{} and the 95\% limits of agreement are $-15.3$ to $+12.0$\px{} (CI of the lower limit $-17.2$ to $-14.8$, of the upper $11.5$ to $13.7$); the standard deviation is 5.8\px{} between roots and 3.9\px{} between repeats of the same root. The median annotated distance over all 512 pairs is 21.6\px{} (interquartile range 11.5--33.5). Only 34.5\% of all reference pairs are recovered with a distance error of at most 4\px. The limits of agreement are as wide as the quantity itself, so the distance is not measured precisely enough to grade a filling, and the limiting factor is the apex.

\begin{figure}[t]
\centering
\includegraphics[width=\columnwidth]{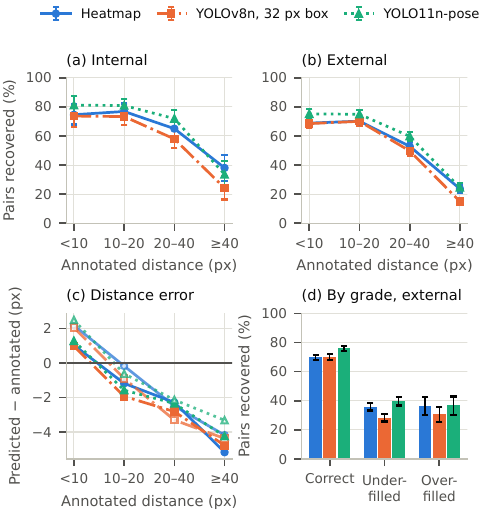}
\caption{Recovery of annotated pairs (20\px) by annotated apex-to-filling distance, in cross-validation (a) and on the external set (b); (c) signed error of the predicted distance for recovered pairs (filled markers: internal; open: external); (d) recovery by filling-length label on the external set. Bars: 95\% CI over images.}
\label{fig:dist}
\end{figure}

\textbf{Dependence on the distance to be measured.} Recovery of a root depends on its annotated apex-to-filling distance (Fig.~\ref{fig:dist}). The heatmap network recovers 75\% (CI 68--82) of pairs with a distance below 10\px, 77\% at 10--20\px, 65\% at 20--40\px{} and 38\% (29--47) at 40\px{} or more; YOLOv8n recovers 74\%, 73\%, 58\% and 24\%, the pose model 81\%, 81\%, 72\% and 34\%. The loss lies mainly in the apex, whose recall falls from 78\% to 51\% for the heatmap network, against 87\% to 78\% for the filling end. Among recovered pairs the predicted distance is too long by 1.0\px{} in the shortest bin and too short by 5.2\px{} in the longest (YOLOv8n: $+1.0$ and $-4.8$\px). Predictions are thus drawn towards a short distance: an apex far from the filling end is missed more often and, when found, is placed too close to it. Every method is least reliable on the roots that deviate most.

\subsection{Robustness}
\label{sec:robust}
\textbf{Same-tooth groups and the earlier runs.} In the core comparison no same-tooth group is divided between folds, so no test image has a known repeated exposure among the training or validation images. The earlier five repeats of the core methods used folds drawn before the groups were known (18 to 22 test images per repeat had another exposure of the same tooth in training) and library version 8.4.211 in two repeats. In those runs the heatmap network reached 81.4\% at 20\px{} and 66.3\% at 8\px, as it does here (81.4\% and 66.9\%). YOLOv8n reached 78.0\% and 66.1\%, against 76.9\% and 64.5\% here, so the difference between the methods was 3.3 (CI 1.8--5.0) at 20\px{} and 0.3 (CI $-1.8$ to $2.3$) at 8\px. Within the earlier runs YOLOv8n scored 79.1\% and 66.4\% in the two repeats on version 8.4.211 and 77.3\% and 65.8\% in the three on version 8.4.215. The design does not separate the effects of fold grouping, of the library version and of the changed fold assignment, so the cause of the lower detector result is not established; removing the affected test images from the earlier runs had changed F1 by at most 0.3 points at 20\px{} and 0.7 at 8\px{} for any method. Together the two sets of runs show that the difference at 20\px{} is stable (3.3 and 4.5, positive in all ten repeats) and that the difference at 8\px{} is not: it moved by two points between two sets of five repeats. Repeated exposures that the search did not find cannot be excluded.

\textbf{Source set.} In the random folds, F1 of the reference at 20\px{} lies between 78.9\% and 84.4\% across the five source sets, and it is above YOLOv8n in each (73.8--80.4\%). With whole source sets held out (Table~\ref{tab:loso}; one seed, library version 8.4.215) the heatmap network reaches 81.2\% and YOLOv8n 78.3\% at 20\px{} (difference 2.9, CI 1.0--4.8, adjusted $p=0.002$; heatmap network ahead in all five sets), and 67.3\% and 66.8\% at 8\px{} (0.4, CI $-1.9$ to $2.7$). The lead at 20\px{} does not depend on test images sharing a source set with training images; at 8\px{} this single run shows no difference, like the earlier runs and unlike the core comparison. Three same-tooth groups span two source sets, so nine held-out images have another exposure of the same tooth in training; removing them changes F1 by at most 0.1. The five sets come from one publisher and evidently overlap, so this is not a test on independent data.

\begin{table}[t]
\caption{Leave-one-source-out cross-validation (one seed): F1 in \% on each held-out source set at 20\px, and pooled over the 261 images with 95\% CI. Pose: YOLO11n-pose.}
\label{tab:loso}
\centering
\footnotesize
\setlength{\tabcolsep}{2.4pt}
\begin{tabular}{@{}lccc@{}}
\toprule
Held-out set (images) & Heatmap & YOLOv8n & Pose \\
\midrule
Set 3 (34) & 81.6 & 78.9 & 75.0 \\
Set 5 (41) & 84.7 & 81.3 & 78.2 \\
Set 6 (69) & 83.0 & 78.8 & 80.8 \\
Set 7 (54) & 79.5 & 79.4 & 76.6 \\
Set 8 (63) & 77.8 & 74.1 & 75.1 \\
\midrule
Pooled, 20\px & 81.2 [78.9, 83.4] & 78.3 [76.0, 80.6] & 77.5 [74.8, 80.0] \\
Pooled, 8\px & 67.3 [64.4, 70.0] & 66.8 [63.8, 69.7] & 56.9 [53.7, 60.0] \\
Pooled, 4\px & 48.9 [46.2, 51.7] & 50.2 [47.2, 53.3] & 32.9 [29.9, 36.2] \\
\bottomrule
\end{tabular}
\end{table}

\begin{figure}[t]
\centering
\includegraphics[width=\columnwidth]{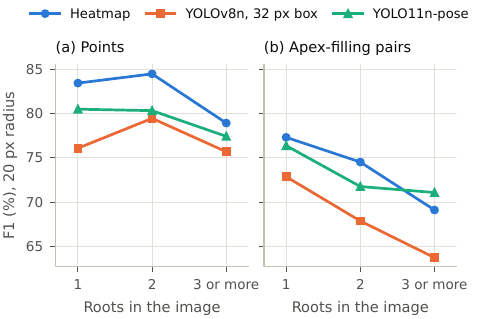}
\caption{F1 by number of roots in the image (20\px{} radius; mean of five repeats).}
\label{fig:roots}
\end{figure}

\textbf{Number of roots.} Point F1 at 20\px{} is lower on images with three or more roots than on single-root images for the heatmap network (Fig.~\ref{fig:roots}): 78.9\% (CI 76.4--81.5) against 83.4\% (78.9--87.5); for YOLOv8n it is 75.7\% (72.8--78.6) against 76.1\% (70.5--81.5). The intervals overlap, so a loss with root count is not established. The difference between the two methods is 7.3, 5.0 and 3.2 points for one, two and three or more roots, and its interval excludes zero in every stratum. At pair level the two do not differ significantly on single-root images (77.3\% and 72.9\%; difference 4.4, CI $-1.2$ to $9.8$) and the heatmap network is ahead on three or more roots (69.1\% against 63.8\%; difference 5.4, CI 2.0--8.7). The pose model, which predicts each root as one instance, reaches 76.4\% and 71.1\%. These subgroup intervals are not adjusted for multiplicity.

\subsection{Ablations}
The ablations were run on the earlier, ungrouped folds; each configuration is compared with the reference or baseline trained on the same folds, and the values of this subsection are those of the earlier runs unless stated.

\begin{figure}[t]
\centering
\includegraphics[width=\columnwidth]{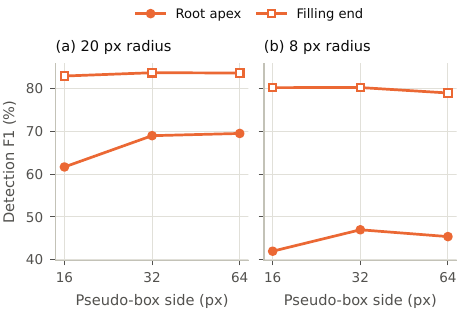}
\caption{Effect of the pseudo-box side (YOLO11n) at a loose and a strict matching radius.}
\label{fig:box}
\end{figure}

\textbf{Pseudo-box size.} With YOLO11n a 16\px{} box loses 7.3 points of apex F1 against 32\px{} at a 20\px{} radius and 5.0 points at 8\px; 64\px{} brings no gain (Fig.~\ref{fig:box}). The filling end is almost insensitive. The MRE of matched points rises with box size (4.02, 4.39, 4.61\px).

\textbf{Detector variant.} At a 32\px{} box in the first two repeats, YOLOv8n (79.1\%) and YOLO11s (77.9\%) are above YOLO11n (76.8\%); YOLO11m, intended as the capacity-matched baseline, is the worst (72.0\%). In repeats three to five YOLOv8s equals YOLOv8n (77.2\% and 77.3\%). With about 177 training images larger detectors bring nothing or overfit, so the study has no valid capacity-matched comparison. Over all runs, the selected NMS threshold was 0.3 in 167 of 195 YOLO trainings.

\textbf{Tuning the strongest detector.} Three settings were tried on YOLOv8n in repeats three to five, where the default reaches 77.3\% and the reference 80.9\% at 20\px. Training without mosaic gives 79.0\%, the library's TTA 78.3\%, and a 960\px{} input 73.9\% with a large spread between repeats (69.2--77.7\%). The reference stays ahead of each at 20\px{} (2.0 to 7.0 points, adjusted $p\le0.014$) and of none but the 960\px{} model at 8\px{} ($-0.4$ to $+1.0$). The best tuned detector thus narrows the gap at the loose radius from 3.6 to 2.0 points in these runs and does not close it.

\textbf{Encoder.} A ResNet-50 encoder does not differ from ResNet-34 in F1 at any radius (80.3\% vs.\ 80.9\% at 20\px; difference 0.6, CI $-0.6$ to $1.8$); its matched points are slightly more precise (MRE 4.38 vs.\ 4.65\px, adjusted $p=0.007$).

\textbf{Pairing head.} The variant with an offset head does not differ from the reference at any radius or on any pair metric (Table~\ref{tab:diff}; pair F1 74.1\% vs.\ 73.4\% in the same repeats). It was 1.1 points below the reference in one repeat and 1.9 above in the other.

\textbf{Test-time augmentation.} Averaging over four flips is the only modification that improves the heatmap network at every radius (core comparison: 1.5 to 2.8 points of F1, adjusted $p=0.001$, in every repeat) at four times the inference cost. For YOLOv8n the library's TTA adds 1.0 point at 20\px{} and nothing at 8\px.

\begin{figure}[t]
\centering
\includegraphics[width=\columnwidth]{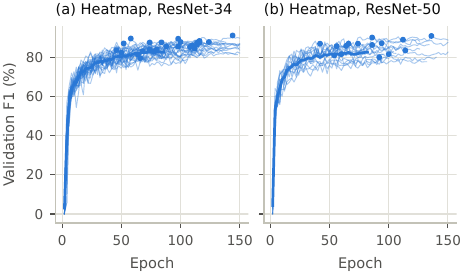}
\caption{Validation F1 during training (thin lines: individual trainings; thick: mean; dots: selected checkpoints). (a) Core comparison; (b) earlier runs.}
\label{fig:train}
\end{figure}

\textbf{Convergence.} Validation F1 flattens after about 60 epochs (Fig.~\ref{fig:train}); 17 of the 25 heatmap trainings of the core comparison stopped early.

\subsection{External test}
On the \extN{} external radiographs (\extApexN{} apices, \extTipN{} derived filling ends), the twenty-five heatmap fold models reached an F1 of \extF\% at 20\px{} (95\% CI \extFci; range over models \extFrange), against 81.4\% in cross-validation, with precision \extP\% and recall \extR\% (Table~\ref{tab:ext}). At 8\px{} F1 was \extFeight\% against 66.9\%. Apex F1 fell from 76.0\% to \extApexF\% and apex MRE rose from 7.00 to \extApexMRE\px. For the filling end, F1 was \extTipF\% and MRE \extTipMRE\px{} (internal: 86.6\% and 2.67\px), but here the reference is derived from a polygon and the loss cannot be attributed to the model alone. The network thus transfers to an unseen institution with a loss of about 8 points of F1 at the loose radius and 12 at the strict one.

\begin{figure}[t]
\centering
\includegraphics[width=\columnwidth]{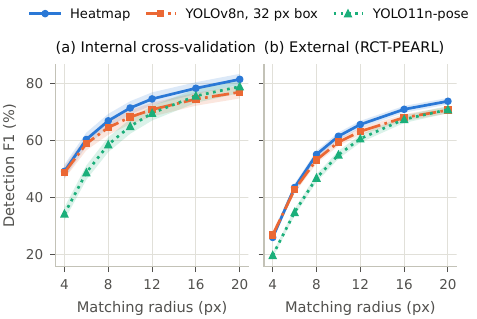}
\caption{Detection F1 against the matching radius in internal cross-validation (core comparison, five repeats) and on the external set (the same fold models; bands: 95\% CI over images).}
\label{fig:ext}
\end{figure}

\textbf{Comparison with the YOLO models.} YOLOv8n lost 6 points (76.9\% to \extYF\% at 20\px) and the pose model 8 (78.9\% to 70.8\%). The heatmap network stayed ahead of YOLOv8n at 20\px{} (difference 3.1, CI 2.6--3.7, $p=0.001$) and also at 8\px{} (1.9, CI 1.3--2.6, $p=0.001$); at 4\px{} the detector was slightly ahead ($-0.9$, CI $-1.5$ to $-0.3$; Fig.~\ref{fig:ext}). These intervals hold the trained models fixed; in cross-validation the variation between training runs was large enough to leave the difference at 8\px{} unsettled, so the external result at 8\px{} supports a lead of the heatmap network for these models and does not settle the comparison of the two representations. As in development, the advantage lay in the apex (4.9 points at 20\px) and the MRE of matched points was slightly lower for the detector (6.07 vs.\ 6.24\px). Against the pose model the heatmap network was ahead in point F1 at every radius (2.9 points at 20\px, 8.3 at 8\px) but not in pair F1 (62.9\% vs.\ 63.1\%). The external ranking of methods agrees with the internal one.

\begin{table}[t]
\caption{External test on RCT-PEARL (\extN{} images; mean over the twenty-five fold models of the core comparison per method, no adaptation, no TTA). F1 in \%; MRE and length error in pixels of the $640\times640$ frame at 20\px. Pose: YOLO11n-pose. Middle rows: percentage of reference pairs of each filling-length label recovered within 20\px. Screening rows: end-to-end screening for under-filling with the threshold from a calibration half, test half evaluated (mean and 2.5th--97.5th percentile over 200 splits). Last rows: errors of matched points and pairs in original image pixels.}
\label{tab:ext}
\centering
\footnotesize
\setlength{\tabcolsep}{1.6pt}
\resizebox{\columnwidth}{!}{%
\begin{tabular}{@{}lccc@{}}
\toprule
 & Heatmap & YOLOv8n & Pose \\
\midrule
F1 at 20\px & 73.7 [72.6, 74.9] & 70.6 [69.4, 71.7] & 70.8 [69.5, 72.1] \\
F1 at 8\px & 55.0 & 53.1 & 46.7 \\
F1 at 4\px & 25.9 & 26.7 & 19.6 \\
P / R at 20\px & 79.8 / 68.8 & 74.8 / 67.2 & 76.9 / 66.0 \\
Apex F1 at 20\px & 69.7 & 64.8 & 66.6 \\
Filling-end F1 at 20\px & 77.7 & 75.9 & 75.0 \\
MRE & 6.24 & 6.07 & 7.04 \\
Pair F1 at 20\px & 62.9 & 59.5 & 63.1 \\
Length error & 5.88 & 5.83 & 6.46 \\
\midrule
Correct (\extNcorrect) & 70 & 70 & 76 \\
Under-filled (\extNunder) & 36 & 28 & 40 \\
Over-filled (\extNover) & 36 & 31 & 37 \\
\midrule
Sensitivity, under-filled & 27 [24, 31] & 20 [17, 23] & 30 [26, 33] \\
Correct fillings flagged & 6 [4, 9] & 5 [3, 7] & 8 [5, 10] \\
\midrule
Apex MRE, original px & 12.1 & 12.0 & 12.9 \\
Filling-end MRE, original px & 8.0 & 7.8 & 9.8 \\
Length error, original px & 9.4 & 9.3 & 10.3 \\
\bottomrule
\end{tabular}}
\end{table}

\textbf{Relation to the clinical label.} RCT-PEARL labels each filling as correct (\extNcorrect), under-filled (\extNunder) or over-filled (\extNover). Among pairs that the heatmap models recovered, the predicted apex-to-filling distance, converted to original image pixels, separated under-filled from correct fillings with an area under the ROC curve of \extAUCpred, against \extAUCref{} for the reference distance on the same pairs; YOLOv8n and the pose model both gave 0.92. This figure is conditional on recovery and overstates usefulness: the heatmap models recovered \extRecCorrect\% of correctly filled pairs but only \extRecUnder\% of under-filled and \extRecOver\% of over-filled ones, and the YOLO models show the same pattern (Table~\ref{tab:ext}). In under-filled roots the filling end was found and the apex missed in 28\% of cases for the heatmap network and 36\% for YOLOv8n, against 11\% and 12\% in correctly filled roots. As in development, recovery fell with the annotated distance (Fig.~\ref{fig:dist}): from 69\% of pairs below 10\px{} to 24\% at 40\px{} or more for the heatmap network, and from 68\% to 15\% for YOLOv8n.

\textbf{End-to-end screening.} The threshold found on the calibration halves was 42.6 original pixels on average (40.0--45.4 over the splits); on the reference distances of the test halves it separates under-filled from correct fillings with a sensitivity of 91\% and a specificity of 94\%. Applied to the predictions, with unrecovered roots counted as not flagged, the heatmap network identifies 27\% of under-filled roots (24--31 over the splits), YOLOv8n 20\% (17--23) and the pose model 30\% (26--33), while flagging 6\%, 5\% and 8\% of correctly filled roots. With one threshold set on all images the figures are the same within one point (27\%, 19\%, 29\%). Among the under-filled roots that were recovered, 74\%, 68\% and 73\% were flagged; 64\%, 72\% and 60\% of all under-filled roots could not be assessed because the pair was not recovered. Every method thus fails most often on the fillings that an assessment tool exists to find, and none is usable for screening. An unsigned distance cannot identify over-extension, which we did not analyse further.

\textbf{Errors in original pixels.} Converted to the pixels of the original images, the MRE of matched points at the 20\px{} radius is 12.1 for the apex and 8.0 for the filling end with the heatmap network (YOLOv8n: 12.0 and 7.8), and the mean error of the apex-to-filling distance is 9.4 (9.3). The ranking of methods is unchanged.

\section{Discussion}

\subsection{What the comparison shows}
Under identical splits, augmentation ranges and threshold selection, the heatmap network located more landmarks than a well-chosen box detector at loose and intermediate radii (4.5 points of F1 at 20\px, 3.2 at 10\px), in each of five training repeats; the lead at 20\px{} was also present in the earlier runs, with source sets held out and on external data. It shrank with the radius: 2.4 points at 8\px, not significant after adjustment, and none at 4\px; in the earlier set of five repeats the difference at 8\px{} was 0.3. The precision of matched points did not differ. The data therefore support neither the claim that one representation is better at the radii that matter for measurement nor the claim that the two are equal there: the interval at 8\px{} reaches from 0.5 to 4.3 points. Whether a prediction 8 to 20\px{} from an annotated apex counts as a detection is a matter of definition, and this explains part of the disagreement in earlier comparisons~\cite{banks2026periodontal,tian2026abl}: a study reporting detection rate at a generous radius favours the heatmap model more than one reporting it at a strict radius or reporting mean error over matched points. We consider a comparison at a single radius uninterpretable and recommend reporting the full curve.

Three choices mattered more than the representation: the pseudo-box size (up to 7 points of apex F1), the detector variant (7 points of F1 between YOLO11m and YOLOv8n) and the use of keypoint-pose regression, which lost 8 points of F1 at 8\px. More capacity helped neither family: ResNet-50 equalled ResNet-34 and YOLOv8s equalled YOLOv8n. The poor fine precision of the pose model agrees with the weak apex result of a YOLO-pose baseline on DenPAR~\cite{rasnayaka2025denpar}.

\subsection{Negative results and the value of repetition}
The pairing head, designed to resolve ambiguous pairings in multi-rooted teeth, changed nothing; the errors that remain at pair level come from missed or misplaced apices. In a preliminary single cross-validation run the plain network exceeded the pairing variant by 1.6 points of F1, and the second repeat reversed the sign. Differences of this size between models trained on about 180 images are within run-to-run variation: over five repeats the F1 of one method varied by about one point (SD 0.8--0.9) and the difference between two methods at 8\px{} by 1.4, and between two sets of five repeats the mean difference at 8\px{} moved by two points. A single cross-validation run cannot rank methods that are this close, and five repeats were not enough to settle the comparison at 8\px.

\subsection{Clinical meaning}
This is a comparison of methods, and it does not show that either approach can assess a root filling. The distance is in pixels of an anisotropically resized image, the limits of agreement are as wide as the distance itself, and the clinical grades were not evaluated on the development data. The pre-specified 20\px{} radius, at which the heatmap network leads, is about as large as the median distance to be measured; at 8\px{} its lead is not established and at 4\px{} there is none. Recovery falls with the annotated distance, so the roots with the largest deviation are those most often missed. On the external set, where such labels exist, the predicted distance was informative for the roots the model found, but no method found more than about four in ten of the under- and over-filled roots, and end-to-end sensitivity for under-filling was 20--30\%. A misplaced apex is not a benign error: an apex predicted too far apically turns an over-extended filling into an apparently adequate one. What the results do show is where the difficulty lies. The filling end, a high-contrast structure, is located to within a few pixels by every method; the apex, a low-contrast contour often superimposed on bone or other roots, is not, as is the case for human readers~\cite{reit1983observer}.

\subsection{Limitations}
\label{sec:limits}
\textbf{Data.} The development set is small and of undocumented origin: the institution, the period, the device, the selection of cases and the consent and ethics status of the original collection are unknown, as are patient identifiers, demographic data and acquisition parameters. Repeated exposures of the same tooth were found after the first runs; the core comparison was repeated with these groups kept in one fold, the ablations were not, and patient-level leakage cannot be excluded. Performance by sex, age, tooth type or imaging device cannot be assessed, so nothing can be said about bias across patient groups. The five source sets have one publisher; only RCT-PEARL is independent.

\textbf{Reference standard.} Each landmark was annotated once by annotators whose qualification is not documented. Without inter-observer error, the accuracy that any model could reach is unknown, and part of the 7\px{} apex error may be annotation variability. No human reader was evaluated for comparison. Reference pairs, and the external filling-end points, are derived by rule.

\textbf{Geometry.} No physical unit is available, and the images were stretched to a square, so a pixel does not correspond to the same length in the two directions or across images. A periapical radiograph is a projection; the radiographic apex is not the apical foramen, and angulation changes the apparent distance.

\textbf{Comparison.} One heatmap architecture, with two encoders, is compared with one detector family at one resolution; no top-down pipeline and no rule based on image intensity was tested. The heatmap pipeline had more development effort on these data than the baselines; the tuning of YOLOv8n covered three settings, not a search. The larger detectors failed as capacity control, and the mask-based endpoint rule of Hsu \emph{et al.}~\cite{hsu2026multitask} could not be implemented for lack of masks. The ablation runs used ungrouped folds and two versions of the detector library, so their rows are comparable only with their own reference. The lower detector result of the repeated core comparison is unexplained. The screening threshold is in pixels of images without known spacing. The landmark type ``filling end'' pools completed fillings with cone or instrument tips.

\textbf{Statistics.} The multi-radius, subgroup, source-set and distance analyses, the additional repeats and the detector tuning are post hoc, and the core comparison was repeated after its first results were known; both sets of runs are reported. Training variance enters the intervals of the primary comparison only, estimated from five repeats; configurations outside it have two or three repeats, and the leave-one-source-out run has one.

\section{Conclusion}
For locating the root apex and the filling end of each root on periapical radiographs, a heatmap network was ahead of a small YOLO box detector by 4.5 points of F1 when matches up to 20\px{} were accepted and by 3.2 points at 10\px, in each of five repeats. At 8\px{} its lead of 2.4 points was not established after adjustment for multiple testing and had been absent in an earlier set of runs; at 4\px{} the two did not differ, and matched points were equally precise. Keypoint-pose regression was clearly less precise, and pseudo-box size and detector variant mattered as much as the representation. Holding out each source set gave the same result at 20\px. The filling end is located reliably, the apex is not, roots with a long apex-to-filling distance are missed most often, and the derived distance is not accurate enough for clinical grading. On an external dataset all methods lost 6 to 8 points of F1, kept their order, and identified at most a third of the under-filled roots. The study compares methods and validates none of them clinically. Progress on this task depends less on the output representation than on data: a documented, multi-reader reference standard with physical pixel spacing.

\section*{Data, Code and Ethics}
The development images and annotations are public (Roboflow Universe, workspace and projects named in Section~III-A, CC~BY~4.0); RCT-PEARL~\cite{rasnayake2026rctpearl} and DenPAR~\cite{rasnayaka2025denpar} are public under CC~BY~4.0. This study is a secondary analysis of public images without patient identifiers; no ethics approval was sought for it, and the consent and ethics status of the original collection of the development images is not documented. Code, same-tooth groups, model predictions and result tables: \url{https://github.com/Mustafa-bacha/apex-rcf-landmarks}.

\bibliographystyle{IEEEtran}
\bibliography{references}

\end{document}